\RequirePackage[T1]{fontenc}
\documentclass[journal,letterpaper,10pt]{IEEEtran}
\usepackage{mathptmx}
\usepackage{amsmath,amssymb}
\usepackage{cite}
\usepackage{graphicx}
\usepackage{booktabs}
\usepackage{tabularx}
\usepackage{url}
\graphicspath{{figures/}}
\newcommand{\papertitle}{DexWAR: Reliable Dexterous Manipulation via World~Model-Guided Action Refinement}
\ifdefined
\fi
\newcommand{\basepol}{\ensuremath{\pi_{0.5}}}
\newcommand{\obj}{\textit{rand-obj}}
\newcommand{\full}{\textit{rand-full}}
\newcolumntype{L}{>{\raggedright\arraybackslash}X}



\usepackage{colortbl}
\definecolor{methodrow}{RGB}{225,237,250}

\newcommand{\authorline}{%
  Changhong He\textsuperscript{1,2}\qquad
  Xuetao Xing\textsuperscript{2,\ensuremath{\dagger}}\qquad
  Zhibo Zhang\textsuperscript{3,2}}
\newcommand{\affiliationline}{%
  \textsuperscript{1}School of Mechanical Engineering and Automation, Beihang University\qquad
  \textsuperscript{2}LinkerBot\\[2pt]
  \textsuperscript{3}School of Artificial Intelligence, Beihang University}
\newcommand{\creditline}{\textsuperscript{\ensuremath{\dagger}}Corresponding author}
\newcommand{\preprinttitle}{%
  \noindent\includegraphics[height=38bp]{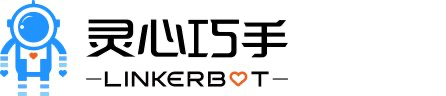}\par
  \vspace{10pt}
  \begingroup\centering
  {\fontsize{23}{27}\selectfont\papertitle\par}
  \vspace{10pt}{\large\authorline\par}
  \vspace{5pt}{\normalsize\affiliationline\par}
  \vspace{4pt}{\small\creditline\par}
  \endgroup
  \vspace{6pt}}

\begin{document}
\pagestyle{empty}
\twocolumn[{\preprinttitle}]
\thispagestyle{empty}
\begin{abstract}
In contact-rich dexterous manipulation, world models enable action refinement before execution by predicting action consequences.
However, existing world models primarily rely on visual predictions, which struggle to distinguish physically different interactions with similar visual appearances but distinct contact states and mechanical loads.
Moreover, relating short-term predictions to eventual task success and using this relationship to refine action sequences remains challenging.
To address these challenges, we propose DexWAR, a framework that uses a world model to guide action refinement for reliable dexterous manipulation.
To capture load changes that are difficult to discern visually, we develop a torque-augmented world model that jointly predicts future visual features and torque trajectories for action sequences proposed by a vision-language-action (VLA) policy.
We introduce an action evaluator that maps the world model's short-term predictions to a score indicative of eventual task success.
We propose failure-aware state sampling (FASS) to train the evaluator by contrasting successful and failed rollouts that start from the same decision state with different actions.
At inference time, DexWAR backpropagates the score gradient through the world model to the action sequence and iteratively refines the actions while keeping all model parameters fixed.
In simulation, DexWAR achieves a mean success rate of 65.42\% on eight DexSuite tasks.
On eight DexJoCo tasks, the corresponding rates are 69.58\% under \obj{} and 52.33\% under \full{}.
We will report results for the DexJoCo2 industrial tasks in a future update.
On real-world industrial assembly tasks, DexWAR achieves a mean success rate of 41.5\%, an improvement of 14.5 percentage points over the base policy.

\end{abstract}
\section{Introduction}
\label{sec:intro}
\begin{figure}[!t]
  \centering
  \includegraphics[width=\columnwidth,pagebox=cropbox,clip]{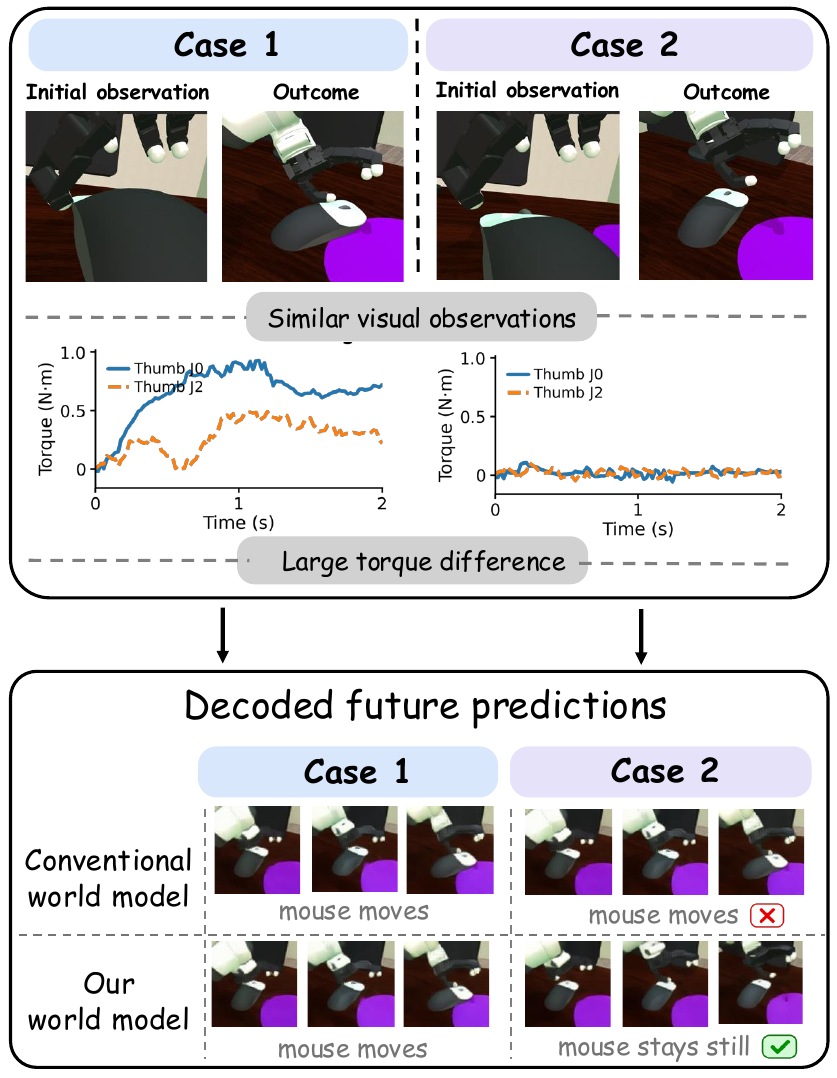}
  \caption{\textbf{Similar appearance, different mechanical consequences.}
  Two mouse interactions start from similar views but produce different thumb torques and outcomes. The decoded predictions below show that the conventional world model predicts motion in both cases. The torque-augmented model correctly predicts that the mouse stays still in Case~2.}
  \label{fig:teaser}
\end{figure}
\IEEEPARstart{R}{obots} must align parts precisely in assembly~\cite{Pashupathy2026DualControl} and control finger placement in dexterous tasks~\cite{Zhang2026DexTac}.
Advances in vision-language-action (VLA) policies have enabled robots to perform a wide range of complex manipulation tasks from visual observations and language instructions~\cite{pi05}.
In contact-rich dexterous manipulation, however, even a small deviation in position or timing can redistribute contact forces and lead to task failure.
Improving the reliability of VLA policies during complex physical interactions remains a key challenge.

Recent studies have improved manipulation reliability through policy learning, multimodal perception, and action selection.
Reinforcement learning uses interaction feedback to adapt VLA policies to target tasks~\cite{Su2026IGRFT}.
Visuotactile feedback helps maintain finger contacts~\cite{Zhang2026DexTac}, while tactile histories help predict how articulated objects move~\cite{Zhao2026TacManTurbo}.
Value-guided methods improve action selection at inference time by estimating the expected returns of candidate actions~\cite{vgps,dexwac}.
Building on these advances, a robot could refine a proposed action sequence before execution by predicting its physical consequences and assessing how they would affect task success.

Action-conditioned world models enable such predictive action refinement.
Prior work has used predictions of future visual features to guide action planning and optimization~\cite{dinowm,jepa}.
Recent studies have extended prediction to end-effector wrenches~\cite{fawam} and tactile states~\cite{feelworld}.
In multifingered manipulation, however, visually similar interactions can involve markedly different contact states and mechanical loads (Fig.~\ref{fig:teaser}).
Actuator torques provide proprioceptive information about changes in joint loads.
On robots with built-in torque feedback, these signals are directly available without additional tactile sensors.
Using torque histories to jointly predict future visual features and torque trajectories thus offers a practical way to model physical interactions in dexterous manipulation.

Relating short-term predictions of visual features and torque trajectories to eventual task success remains challenging.
To guide action refinement, an action evaluator must learn to rank candidate action sequences at a given decision state.
When trajectories start from different states, differences in their outcomes may reflect both the initial conditions and the actions taken.
Comparing successful and failed rollouts from the same decision state provides direct supervision for ranking alternative actions under matched initial conditions.

To address these challenges, we propose \textbf{DexWAR}, a framework that uses a world model to refine actions for reliable dexterous manipulation.
Given an action sequence from a VLA policy, a torque-augmented world model jointly predicts future visual features and torque trajectories from current images, robot state, and recent actuator torques.
To relate these predictions to task success, we introduce failure-aware state sampling (FASS).
FASS revisits decision states along failed trajectories and prioritizes those with both successful and failed continuations.
An action evaluator learns to score predicted consequences from the final outcomes of these branches.
At inference time, DexWAR backpropagates the score gradient through the world model to iteratively refine the actions proposed by the base policy while keeping all model parameters fixed.

We evaluate DexWAR in closed-loop simulation and on a dual-arm robot.
On eight DexSuite tasks~\cite{houssaini2026dexsuite}, DexWAR raises the success rate of \basepol{} from 58.08\% to 65.42\%.
On eight DexJoCo tasks~\cite{wang2026dexjoco}, DexWAR achieves mean success rates of 69.58\% under \obj{} and 52.33\% under \full{}.
On two real-world industrial assembly tasks, DexWAR achieves a mean success rate of 41.5\%, compared with 27.0\% for \basepol{}.

Our main contributions are fourfold.
\begin{itemize}
\item We introduce DexWAR, a world model-guided action refinement framework for dexterous manipulation. DexWAR formulates predicted task success as a differentiable objective and directly optimizes VLA action sequences at inference time while keeping the base policy fixed.
\item We develop a torque-augmented world model that jointly predicts future visual features and torque trajectories to capture changes in mechanical load that are difficult to discern from visual observations alone.
\item We propose failure-aware state sampling (FASS) to identify decision states along failed trajectories from which task success remains attainable. By contrasting the outcomes of alternative actions from the same state, we train an action evaluator to relate short-term physical predictions to eventual task success.
\item We conduct extensive experiments on two simulation benchmarks, DexSuite and DexJoCo, and real-world industrial assembly tasks. DexWAR outperforms the corresponding \basepol{} baselines across all evaluated simulation tasks and improves the mean success rate on real-world assembly tasks by 14.5 percentage points.
\end{itemize}

\section{Related Work}
\label{sec:related}

\subsection{Learning-Based Dexterous Manipulation}
Human demonstrations reduce the need to discover coordinated arm and finger motions through exploration alone.
They can guide both policy initialization and subsequent reinforcement learning~\cite{dapg}. Retargeting human hand motion to a robotic hand also provides training data for imitation learning~\cite{dexcap}.
To capture the timing of coordinated movements, Action Chunking with Transformers (ACT)~\cite{act} and Diffusion Policy~\cite{dp} model consecutive commands jointly.
Across tasks, skill-aware diffusion~\cite{Huang2026SADiff} exploits the common motion patterns of a given skill.

VLA policies connect these motor skills to tasks specified in natural language.
For instance, \basepol{} learns from heterogeneous data spanning multiple tasks and robot platforms~\cite{pi05}, while DexGraspVLA~\cite{dexgraspvla} combines language-guided planning with a diffusion policy for dexterous grasping.
Feedback from the robot's own interactions can further guide policy adaptation on long-horizon tasks~\cite{Su2026IGRFT}.

Even when a policy closely reproduces a demonstrated motion, a small change in the relative pose of the hand and object can alter where the fingers make contact.
Tactile demonstrations and feedback allow policies to regulate contact forces~\cite{kinedex} and maintain contact at desired locations~\cite{Zhang2026DexTac}.

Demonstrations and interaction data shape the motions a policy proposes, while tactile feedback helps regulate contact during execution.
Even with an accurate estimate of the current contact state, it can be difficult to judge before execution whether a small adjustment to a proposed motion would improve the likelihood of task success.

\subsection{World Models for Robotic Manipulation}
A planner can evaluate the consequences of candidate actions using a learned model of state transitions~\cite{pddm} or a predictor of future images~\cite{visualforesight}.
DINO-WM~\cite{dinowm} and the action-conditioned model in V-JEPA~2~\cite{jepa} extend visual planning to pretrained feature spaces.
These representations support planning toward a desired object configuration.
During a grasp, however, the forces maintaining that configuration can change with little visible motion.

Predicting force responses extends planning and control to changes in mechanical load.
FAWAM~\cite{fawam} uses predicted end-effector wrenches as references for feedback control, while MAIA~\cite{maia} combines predicted visual and force responses to anticipate interaction anomalies.
A wrist sensor measures the net force and moment transmitted to the arm.
In a multifingered grasp, changes in the forces exerted by individual fingers can balance internally~\cite{internalforces}, leaving both the object pose and the wrist wrench nearly unchanged.

Predicting tactile signals at individual contacts supports control of contact configurations~\cite{tianfeel} and anticipation of slip~\cite{mandil}.
FeelWorld~\cite{feelworld} predicts tactile states jointly with visual features, and TacForeSight~\cite{tacforesight} conditions tactile forecasts on wrist measurements.

Visual, wrist, and tactile measurements describe a grasp at different scales.
Vision captures object motion, the wrist sensor records the net load, and tactile sensors resolve local changes within the regions they cover.
When object motion is slight and some contacts lie outside those regions, it remains difficult to anticipate how a proposed motion will redistribute loads among the fingers.

\subsection{Action Evaluation and Refinement}
An action score can guide either the selection of a sampled action or the refinement of a proposed motion.
Value-guided selection ranks policy samples by their estimated return~\cite{vgps,dexwac}. Its effectiveness depends in part on whether the policy samples a suitable correction.
Refinement methods can adjust a motion by minimizing the distance between predicted and desired visual features~\cite{dinowm} or steer action generation using value gradients~\cite{gaf}.
Online corrections can also draw on estimates of task progress~\cite{scvla} or forecasts of object motion and their uncertainty~\cite{aegisvla}.

Selecting among samples and adjusting a motion both require sensitivity to differences between actions available at the same decision point.
A score can track progress over a full trajectory yet provide little guidance when nearby actions yield similar short-term progress.
RoboPRM~\cite{roboprm} distinguishes global progress estimation from local ranking and uses subgoal outcomes to supervise comparisons among trajectories that share a history.
ADAPT~\cite{adapt} compares the success rates of alternative actions executed from a common state to derive preferences for policy training.

Comparisons at a common state help separate the effect of an action from the difficulty of the starting conditions.
If every sampled continuation from a state succeeds or every one fails, binary completion labels alone cannot distinguish the actions at that state.
In contact-rich manipulation, the most informative decisions may occur before any difference in task progress becomes visible. The difficulty lies in identifying when small differences in the immediate physical consequences of an action matter for eventual task success.

\section{World Model-Guided Action Refinement}
\label{sec:method}
\begin{figure*}[!t]
  \centering
  \includegraphics[width=\textwidth,pagebox=cropbox,clip]{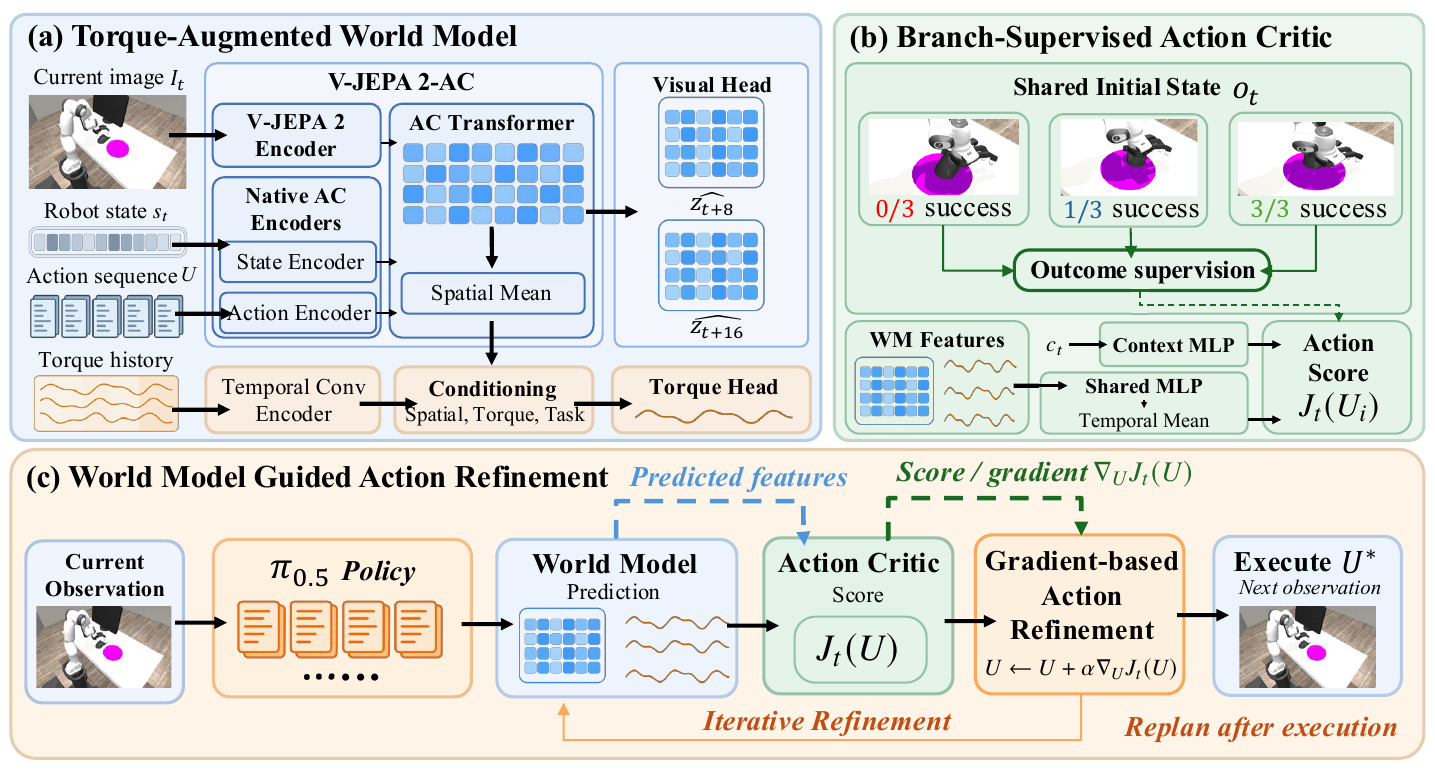}
  \caption{\textbf{Training and action refinement in DexWAR.}
  (a) The world model predicts visual features and torque trajectories from a proposed action sequence.
  (b) The action evaluator (labeled Action Critic) learns from the terminal outcomes of alternative actions taken at a common decision state. The fractions illustrate success frequencies across repeated rollouts.
  (c) At inference time, gradients of the score $J_t(U)$ pass through the frozen world model to refine the arm and finger commands before execution.}
  \label{fig:overview}
\end{figure*}

\subsection{Problem Formulation and Framework Overview}
At each replanning instant $t$, a pretrained VLA policy receives an observation and a language instruction and proposes a sequence of actions.
Under receding-horizon control, only the first part of this sequence will be executed before the robot observes the scene again.
We denote these commands by $U^{(0)}$ and seek a local modification that improves the likelihood of eventual task success while keeping the policy fixed.

The main difficulty is that the task outcome may depend on decisions made well beyond the current planning horizon.
DexWAR separates the prediction of immediate physical consequences from the assessment of their relevance to the final outcome (Fig.~\ref{fig:overview}).
Let $x_t=(I_t,q_t,h_t)$ denote the current image, robot state, and recent history of actuator torques.
For a candidate sequence $U$, a world model $\mathcal W_\theta$ predicts future visual features and torque trajectories. An action evaluator $f_\psi$ interprets these predictions in the context of $x_t$.
Together they define the refinement objective
\begin{equation}
  \max_{U\in\mathcal A}\ J_t(U),\qquad
  J_t(U)=f_\psi\bigl(x_t,\mathcal W_\theta(x_t,U)\bigr),
  \label{eq:refinement-objective}
\end{equation}
where $\mathcal A$ is the set of feasible action sequences and $J_t(U)$ is a learned surrogate for task success.

The two components require different forms of supervision.
Recorded trajectories provide visual and mechanical targets for training the world model.
To train the evaluator, we execute alternative actions from the same decision state and follow each rollout to termination.
FASS prioritizes states where the choice of action can change the outcome.
At inference time, the trained evaluator supplies a gradient through the world model, allowing the robot to refine $U^{(0)}$ without executing the alternatives.

\subsection{Torque-Augmented World Model}
Visual prediction captures changes in the scene over the course of a motion.
The mechanical load can vary substantially within the same interval, even when the initial and final loads are similar.
Predicting torque only at the end of the interval would omit these transient changes.
DexWAR therefore predicts visual features at the end of each action block and a torque trajectory spanning every control step within it.

\subsubsection{Joint prediction of motion and load}
We divide the 16 commands in $U$ into two consecutive blocks of eight.
A frozen visual encoder extracts patch features $Z_0$ from the current image.
For block $j$, an action-conditioned predictor $P_\theta$ produces the visual features $\widehat Z_j$ at the end of the block and a pooled hidden representation $b_j$ of the motion.
The torque head $D_\theta$ combines this representation with the initial loading conditions encoded by $H_\theta$,
\begin{equation}
\begin{aligned}
 (\widehat Z_j,b_j)&=P_\theta(Z_0,\widehat Z_{1:j-1},q_t,U_{1:j}),\\
 (\widehat M_j,\widehat C_j)&=D_\theta\bigl(b_j,H_\theta(h_t)\bigr).
\end{aligned}
\label{eq:predict}
\end{equation}
Here $U_{1:j}$ includes the action blocks through $j$, and $\widehat M_j$ and $\widehat C_j$ denote the actuator and contact torque trajectories within that block.

The first block predicts the visual state at step 8. The second uses this prediction together with both action blocks to forecast the state at step 16.
Both torque predictions share the same eight measured actuator-torque samples preceding the decision, while $b_j$ captures the influence of the proposed motion up to each block.
This distinction allows the model to predict how different commands change the load from a common initial condition.
Contact torques are available as training targets in simulation. At deployment, actuator torques are the only required torque measurements.

\subsubsection{Joint training}
We initialize the predictor from V-JEPA~2-AC~\cite{jepa}.
The training objective combines the $L_1$ error in visual features with separate smooth $L_1$ losses for actuator and contact torques.
Each torque loss has weight 0.1 relative to the visual loss.
Because the torque head uses $b_j$, both visual and mechanical supervision update the shared predictor.

The second prediction depends on the quality of the first.
During training, we compute the second-block losses twice, using the recorded intermediate visual features and the model's own prediction.
The former provides supervision from the observed transition, while the latter exposes the predictor to errors that can propagate across blocks at inference time.

\subsection{Action Evaluation}
The consequences of an action depend on the state in which it is executed.
A change in joint load has to be interpreted together with the motion of the hand and the object.
We therefore evaluate the transition induced by each action block, preserving the correspondence between the predicted motion and the evolution of the load.

For each block, we pair the spatially averaged visual features at its start and end with the two predicted torque trajectories over the same interval.
The resulting representation $e_j$ also includes the current robot state, recent actuator torques, and the block index.
The ordered visual features describe the direction of the transition, while the torque trajectories preserve changes that may be absent from the endpoint observations.

A shared multilayer perceptron $\phi$ encodes both transitions.
We average their encodings over time and apply a scoring head $g$ to evaluate the action sequence as a whole,
\begin{equation}
 J_t(U)=g\!\left(\frac{\phi(e_1)+\phi(e_2)}{2}\right).
 \label{eq:score}
\end{equation}
The block index distinguishes early and late transitions before pooling.
The score is a logit for eventual task success.
Learning to rank small changes to $U$ requires training examples that distinguish the effect of the action from the difficulty of the initial state.

\subsection{Failure-Aware State Sampling}
\label{sec:fass}
Comparing actions at a common state controls for differences in initial conditions, but the resulting labels are informative for ranking only when outcomes differ.
FASS uses failed trajectories to locate decisions at which an alternative action may still lead to success.

\subsubsection{Selecting and branching from decision states}
We run the base policy and revisit replanning points along unsuccessful trajectories.
We also retain states from nominal executions so that the evaluator observes cases in which changing an action disrupts progress.
For each candidate state, we restore the simulator state and observation history before executing each branch.
We vary the policy sampling noise to generate alternative action sequences, execute each sequence, and use the same continuation policy to complete the task.

Task completion gives a branch a positive label. Failures and timeouts receive a negative label.
For an action sequence evaluated more than once at the same state, we use its empirical success rate across valid continuations.
FASS prioritizes states with both successful and failed rollouts. At these states, the evaluator can compare predicted consequences under matched initial conditions and learn which differences are associated with success.

\subsubsection{Learning from outcomes and preferences}
The evaluator learns both to predict the outcome of each candidate and to rank candidates within a state.
Let $y_i$ be the empirical success rate of candidate $i$ at state $x$ and $s_i$ its predicted logit.
For pairs with $y_i>y_j$, the ranking loss encourages $s_i>s_j$, with greater weight on pairs whose success rates differ more,
\begin{equation}
 \mathcal L_{\rm rank}(x)=
 \frac{\sum_{y_i>y_j}(y_i-y_j)\log(1+\exp(s_j-s_i))}
      {\sum_{y_i>y_j}(y_i-y_j)} .
 \label{eq:rank}
\end{equation}
When all candidates have equal labels, we set this term to zero.
Such states still provide supervision through the mean binary cross-entropy loss $\mathcal L_{\rm outcome}$ over candidates.
We combine the two losses as
\begin{equation}
 \mathcal L_{\rm eval}=\mathbb E_x\!\left[
 \mathcal L_{\rm outcome}(x)+0.5\mathcal L_{\rm rank}(x)\right].
 \label{eq:eval}
\end{equation}
Averaging over states gives each decision state equal weight regardless of the number of branches sampled from it.

\subsection{Gradient-Based Action Refinement}
Once the evaluator has learned from the simulated branches, it can score new actions without additional rollouts.
At inference time, we initialize $U^{(0)}$ with the first 16 commands from the 30-step sequence proposed by \basepol{}.
We hold the current observation and all model parameters fixed throughout refinement.

The action sequence affects the score through both predicted motion and predicted load.
For the objective in~\eqref{eq:refinement-objective}, the three prediction paths contribute to the gradient as follows
\begin{equation}
 \nabla_U J_t=
 \sum_{Y\in\{\widehat Z,\widehat M,\widehat C\}}
 \left(\frac{\partial Y}{\partial U}\right)^{\!\top}\nabla_Y J_t .
 \label{eq:grad}
\end{equation}
The gradient for the first block includes its effect on the second prediction.
Consequently, a change to an early command can reflect its predicted consequences later in the sequence.

We use Adam to ascend the score, with separate scaling for the action coordinates.
Let $d^{(k)}$ denote the resulting ascent direction at iteration $k$.
The update
\begin{equation}
 U^{(k+1)}=\Pi_{\mathcal A}\!\left(U^{(k)}+\alpha d^{(k)}\right)
 \label{eq:update}
\end{equation}
uses a step size of $\alpha=0.15$ and projects finger targets onto their joint limits.
We recompute the predicted consequences after each update.
The robot executes the refined sequence and replans from the next observation.

\section{Closed-Loop Simulation Experiments}
\label{sec:experiments}
On DexSuite, we paired trials by initial state to compare direct execution with action refinement.
On DexJoCo, we compared success rates across tasks under two levels of domain randomization.
In both studies, the controller executed 16 commands before replanning.
Each evaluation run comprised 150 trials for a given task and setting, with 50 initializations for each of three environment seeds.
We counted timeouts as failures.

\begin{table*}[!t]
\caption{Closed-loop success rates (\%) on eight DexSuite tasks}
\label{tab:ds}
\centering\footnotesize
\setlength{\tabcolsep}{3.5pt}
\renewcommand{\arraystretch}{1.21}
\newcolumntype{Y}{>{\centering\arraybackslash}X}
\begin{tabularx}{\textwidth}{l*{9}{Y}}
\toprule
Method & \shortstack{Drill to\\Point} & Lift & \shortstack{Pick \&\\Place} & \shortstack{Place\\Fruits} & \shortstack{Rack\\Mug} & \shortstack{Move\\Pan} & Push & Reach & \shortstack{Overall\\Avg.} \\
\midrule
\basepol{} (direct) & 32.67 & 52.00 & 49.33 & 49.33 & 61.33 & 81.33 & 62.00 & 76.67 & 58.08 \\
\rowcolor{methodrow}
\textbf{DexWAR} (Ours) & \textbf{48.67} & \textbf{60.00} & \textbf{55.33} & \textbf{54.00} & \textbf{66.00} & \textbf{90.00} & \textbf{68.00} & \textbf{81.33} & \textbf{65.42} \\
\midrule
Change (pp) & +16.00 & +8.00 & +6.00 & +4.67 & +4.67 & +8.67 & +6.00 & +4.67 & \textbf{+7.33} \\
 
\bottomrule
\end{tabularx}
\end{table*}

\begin{table*}[!t]
\caption{Closed-loop success rates (\%) on eight DexJoCo tasks}
\label{tab:jo}
\centering\footnotesize
\setlength{\tabcolsep}{3.5pt}
\renewcommand{\arraystretch}{1.21}
\newcolumntype{Y}{>{\centering\arraybackslash}X}
\begin{tabularx}{\textwidth}{ll*{6}{Y}cccYY}
\toprule
& & \multicolumn{6}{c}{Single-arm} & \multicolumn{4}{c}{Bimanual} & \\
\cmidrule(lr){3-8}\cmidrule(lr){9-12}
Setting & Method & \shortstack{Hammer\\Nail} & \shortstack{Click\\Mouse} & \shortstack{Pick\\Bucket} & \shortstack{Fold\\Glasses} & \shortstack{Water\\Plant} & Avg. & Assembly & Microwave & Photograph & Avg. & \shortstack{Overall\\Avg.} \\
\midrule
\obj & \basepol{} (reported)~\cite{wang2026dexjoco} & 84.70 & 64.70 & 84.00 & 72.00 & 88.70 & 78.82 & 2.70 & 60.00 & 54.70 & 39.13 & 63.94 \\
\rowcolor{methodrow}
\obj & \textbf{DexWAR} (Ours) & \textbf{90.67} & \textbf{81.33} & \textbf{88.67} & \textbf{75.33} & \textbf{90.00} & \textbf{85.20} & \textbf{8.00} & \textbf{62.67} & \textbf{60.00} & \textbf{43.56} & \textbf{69.58} \\
\midrule
\full & \basepol{} (reported)~\cite{wang2026dexjoco} & 17.30 & 54.70 & 78.70 & 39.30 & 75.30 & 53.06 & 0.70 & 69.30 & 23.30 & 31.10 & 44.83 \\
\rowcolor{methodrow}
\full & \textbf{DexWAR} (Ours) & \textbf{24.67} & \textbf{69.33} & \textbf{82.67} & \textbf{49.33} & \textbf{88.00} & \textbf{62.80} & \textbf{2.00} & \textbf{76.00} & \textbf{26.67} & \textbf{34.89} & \textbf{52.33} \\
 
\bottomrule
\end{tabularx}
\end{table*}

\begin{table*}[!t]
\caption{Real-robot success rates (\%) by assembly step and full task}
\label{tab:real}
\centering\footnotesize
\setlength{\tabcolsep}{3.5pt}
\renewcommand{\arraystretch}{1.21}
\newcolumntype{Y}{>{\centering\arraybackslash}X}
\begin{tabularx}{\textwidth}{l*{10}{Y}}
\toprule
& \multicolumn{4}{c}{Lower piece} & \multicolumn{5}{c}{Upper piece} & \\
\cmidrule(lr){2-5}\cmidrule(lr){6-10}
Method & Motor & Part LB & Part LA & \shortstack{Full\\assembly} & \shortstack{Place\\auxiliary} & Part UA & Part UB & \shortstack{Remove\\auxiliary} & \shortstack{Full\\assembly} & \shortstack{Overall\\Avg.} \\
\midrule
\basepol{} (direct) & 77.0 & 61.0 & 60.0 & 52.0 & 81.0 & 22.0 & 18.0 & 3.0 & 2.0 & 27.0 \\
\rowcolor{methodrow}
\textbf{DexWAR} (Ours) & \textbf{95.0} & \textbf{81.0} & \textbf{68.0} & \textbf{60.0} & \textbf{85.0} & \textbf{56.0} & \textbf{39.0} & \textbf{27.0} & \textbf{23.0} & \textbf{41.5} \\
\bottomrule
\end{tabularx}
\end{table*}

\subsection{Paired Evaluation on DexSuite}
\textbf{Evaluation protocol.}
We evaluated eight Franka--Allegro tasks from DexSuite~\cite{houssaini2026dexsuite}.
Both controllers used the same \basepol{} checkpoint and started from identical simulator states.
We trained a world model for 10,000 updates and an action evaluator for 2,000 updates per task.

\textbf{Task performance.}
DexWAR increased the success rate on all eight tasks (Table~\ref{tab:ds}).
Across 1,200 paired trials, the success rate rose from 58.08\% with direct execution to 65.42\% with DexWAR, a net gain of 7.33 percentage points (pp).
DexWAR achieved its highest success rate on Move Pan (90.00\%) and its largest gain on Drill to Point (16.00~pp).
On Drill to Point, the robot must grasp the drill and align its tip with a target~\cite{houssaini2026dexsuite}.
Because the tip extends beyond the grasp, a small correction in wrist orientation can appreciably change the position of the tip near the target.

\subsection{Domain Randomization on DexJoCo}
We evaluated five single-arm and three bimanual tasks from DexJoCo~\cite{wang2026dexjoco}.
The \obj{} setting varies object positions and table height. The \full{} setting additionally varies camera pose, lighting, and tabletop texture.
We trained separate models for each task and setting.

\textbf{Comparison with the reported baseline.}
DexWAR exceeded the published \basepol{} success rates~\cite[Table~II]{wang2026dexjoco} on all eight tasks in both settings (Table~\ref{tab:jo}).
Averaged over the eight tasks, the difference was 5.64~pp under \obj{} (69.58\% vs.\ 63.94\%) and 7.50~pp under \full{} (52.33\% vs.\ 44.83\%).

\textbf{Task performance.}
Click Mouse showed the largest margin over the reported baseline in both settings (16.63~pp under \obj{} and 14.63~pp under \full{}).
In Fig.~\ref{fig:teaser}, the two interactions start from similar views, but thumb torque rises sharply only when the mouse moves.
By predicting how the load on the thumb evolves, DexWAR can use this difference to evaluate a proposed finger motion before execution.

\section{Real-Robot Evaluation}
\label{sec:assembly}
\textbf{Platform and tasks.}
The robot has two 7-DoF arms, each with a five-fingered, 16-joint hand.
A head camera and two wrist cameras observe the workspace.
The controller issues 46 joint targets at 30~Hz, covering 14 arm joints and 32 hand joints.

We evaluated two bimanual industrial assembly tasks, one for each piece of a module kit.
For the lower piece, the robot places the motor, followed by parts LB and LA.
For the upper piece, it places an auxiliary component, installs parts UA and UB in order, and removes the auxiliary component.

\textbf{Protocol and results.}
Each policy was evaluated in 100 trials per task under the same reset conditions and success criteria.
Table~\ref{tab:real} reports both stepwise and full-assembly success rates.
Averaged equally over the two tasks, full-assembly success rose from 27.0\% with \basepol{} to 41.5\% with DexWAR.
The largest gain was on the upper assembly, where DexWAR raised the full-task success rate from 2\% to 23\%.

\begin{samepage}
DexWAR achieved higher success rates at every step of both assemblies.
Part placement showed the largest improvement in each task.
Success rates rose from 22\% to 56\% for part UA in the upper assembly and from 61\% to 81\% for part LB in the lower assembly.\par
\end{samepage}

\section{Discussion and Conclusion}
DexWAR refines the action sequence proposed by a pretrained VLA policy before execution.
During training, FASS identifies decision states where alternative actions lead to different outcomes.
The evaluator learns to associate these outcomes with the visual features and torque trajectories predicted by the world model.
At inference, DexWAR differentiates the learned score through the frozen world model and updates the action sequence directly.

\newpage 
At each replanning step, DexWAR holds the measured torque history fixed as it varies the proposed commands.
A small change in a finger command can alter the predicted load across joints even when the predicted visual features change little.
DexWAR backpropagates the evaluator's score through the predicted actuator and contact torques (Eq.~\eqref{eq:grad}).
These gradients allow the optimizer to adjust finger commands based on how the predicted loads affect the success score.

\textbf{Limitations.}
While action refinement improves overall task success, it can occasionally disrupt otherwise successful trajectories.
Identifying when to retain the original action sequence remains an important direction for future research.
We evaluate DexWAR with separately trained models for each randomization setting.
Extending the framework to support transfer across diverse operating conditions is a promising direction for future work.

\textbf{Conclusion.}
With the base policy frozen, DexWAR improves success rates across all eight DexSuite tasks and both real-world assembly tasks.
On DexJoCo, DexWAR consistently exceeds the reported baseline across all eight tasks under both randomization settings.
These results demonstrate the effectiveness of world model-guided action refinement for contact-rich dexterous manipulation.
We plan to extend the evaluation to six industrial simulation tasks in DexJoCo2~\cite{dexjoco2}.
Future revisions of this preprint will include additional experimental results.

\clearpage
\IEEEtriggeratref{17}
\bibliographystyle{IEEEtran}
\bibliography{references}
\end{document}